\documentclass{article}

\usepackage[sglblindworkshop,final]{neurips_2026}
\usepackage{graphicx}
\usepackage{tabularx}
\usepackage{algorithm}
\usepackage{algpseudocode}

\usepackage[utf8]{inputenc} %
\usepackage[T1]{fontenc}    %
\usepackage{hyperref}       %
\usepackage{url}            %
\usepackage{booktabs}       %
\usepackage{amsfonts}       %
\usepackage{mathtools}
\usepackage{amssymb}
\usepackage{enumitem}
\usepackage{nicefrac}       %
\usepackage{microtype}      %
\usepackage{xcolor}         %

\title{OPTAgent: From Standalone Solvers to Deployment-Aware Solver Ecosystems}

\author{%
  \textbf{Hanyang Jiang}\textsuperscript{1,*}
  \quad
  \textbf{Changkun Guan}\textsuperscript{1,*}
  \quad
  \textbf{Miao Li}\textsuperscript{1,*}
  \\
  \textbf{Danlin Li}\textsuperscript{1}
  \quad
  \textbf{Sikai Cheng}\textsuperscript{1}
  \quad
  \textbf{Pascal Van Hentenryck}\textsuperscript{1}
  \quad
  \textbf{Russell Bent}\textsuperscript{2}
  \\[3pt]
  \normalfont
  \textsuperscript{1}Georgia Institute of Technology
  \qquad
  \textsuperscript{2}Los Alamos National Laboratory
  \\
  \textsuperscript{*}Equal contribution
}

\workshoptitle{Second Workshop on ML$\times$OR: Mathematical Foundations and Operational Integration of Machine Learning for Uncertainty-Aware Decision-Making}

\begin{document}
\maketitle

\begin{abstract}
Much of numerical optimization research develops and evaluates individual algorithms or solver components within fixed problem settings. As a result, continued advances in numerical optimization have steadily expanded the toolbox of potential solver methods, configurations, and complementary procedures. 
This has made it increasingly difficult to identify which method to use on a particular problem instance. Moreover, available computational resources add an important dimension to method selection and configuration, in particular when many problems must be solved in a limited amount of time using shared resources.

To address this challenge, we introduce \textsc{OPTAgent}, an agentic policy-synthesis framework that leverages LLMs to construct method selection and configuration policies from a toolbox of optimization solvers. During offline discovery, an LLM proposes and searches a space of compact decision-tree policies that allocates a computational budget to method(s) and their configurations to solve collections of problems. 
At deployment, the compiled deterministic policy replaces the LLM, avoiding the reliability risks of black-box method selection during execution. 
\end{abstract}

\section{Introduction}
Optimization methods are commonly developed and evaluated at the granularity of a single solve: construct a formulation, choose and configure a method, and evaluate a solution. Deployment of optimization, however, often presents a different usage. For example, a last-mile delivery platform must solve a collection of route-planning tasks before dispatch, while electric power contingency analysis must evaluate a collection of candidate failures before operators act \citep{Merchan2024AmazonLastMile,Holland2017ORION,
Adolf2011Contingency}. In such settings, performance depends not only on the quality of each solve, but also on how a finite computational budget is distributed across an optimization workload
\citep{ZilbersteinRussell1996OptimalComposition,
AngelopoulosLopezOrtiz2009Multiproblem,
Kadioglu2011AlgorithmSelectionScheduling}.

Modern deployment, therefore, often introduces a systems-level method identification and coordination problem absent from isolated solver evaluation. For example, the methods available at deployment may include  mature commercial solvers, a growing set of research heuristics, specialized formulations, and complementary procedures that are difficult to choose from. Moreover, a method that is not strongest in isolation may nevertheless be valuable as a probe, repair, or polishing step
\citep{Kerschke2019Survey,Kadioglu2011AlgorithmSelectionScheduling,
Archetti2014Matheuristics}, suggesting that more than one method might be appropriate to use. 
Unfortunately, while algorithm developers can specify a tool's interface, applicability, and validation rules, they cannot anticipate its best composition for every future usage. And even though the end-users understand their workload, operational objective, and computational budget constraints, they must manually engineer and calibrate the methods and their integration, making exhaustive construction and evaluating of possible workflows impractical
\citep{Rice1976,Kotthoff2014Survey,AutoFolio2015}.

We therefore cast this missing integration layer as a deployment-conditioned policy-synthesis problem:
\vspace{-2mm}
{\setlength{\abovedisplayskip}{0pt}
\setlength{\belowdisplayskip}{1pt}\[
\underbrace{\mathcal M=\{\mathsf{Tool}_m\}_{m=1}^{M}}
_{\text{reusable algorithmic capabilities}}
\;+\;
\underbrace{\mathcal S_N=(\mathcal W_N,\mathcal J,B)}
_{\text{deployment specification}}
\quad\longmapsto\quad
\underbrace{\pi_{\mathcal S_N}}
_{\text{deployment-specific policy}},
\]}
where $\mathcal W_N$ is a workload of $N$ optimization problem instances to solve, $\mathcal J$ specifies the workload-level objective, and $B$ is the total computational budget. The resulting policy forms an outer control layer over optimization: as solution states evolve, the policy determines which instance to advance, which method to invoke, and how much of the remaining computational budget to allocate. An inexpensive initial optimization may reveal that an instance should receive additional investment, be handed to a repair method, be revisited later, or be deprioritized in favor of the rest of the workload. Algorithmic capabilities can thus be developed independently, while their state-dependent composition is synthesized for the specific optimization deployment.

\textsc{OPTAgent} develops a framework that separates \emph{policy discovery} from
\emph{policy execution}. Offline, an LLM is used  as a policy proposer, generating compact decision trees from previous policies, workload traces, and failure diagnoses, while a tuner optimizes the policy parameters. At deployment, the selected tree, rather than the LLM, is executed as deterministic code. A separate executor accounts for consumed computational budget and verifies returned solutions. The resulting policy can be inspected, tested, replayed, versioned, and rolled back, and requires neither LLM inference nor textual search history during deployment.

Our contributions are threefold. First, we formulate deployment-aware optimization as adaptive allocation over instance--tool--budget decisions under a shared workload-level objective. Second, we introduce a two-sided integration harness that decouples reusable tool registration from deployment specification and synthesizes the policy connecting them. Third, we develop an offline LLM-guided policy-discovery architecture that compiles the selected policy into a deterministic, auditable, and budget-enforced deployment controller.  These contributions are placed in the context of the literature in Appendix \ref{Sec:related_works}.
\begin{figure}
    \centering    \includegraphics[width=0.95\linewidth]{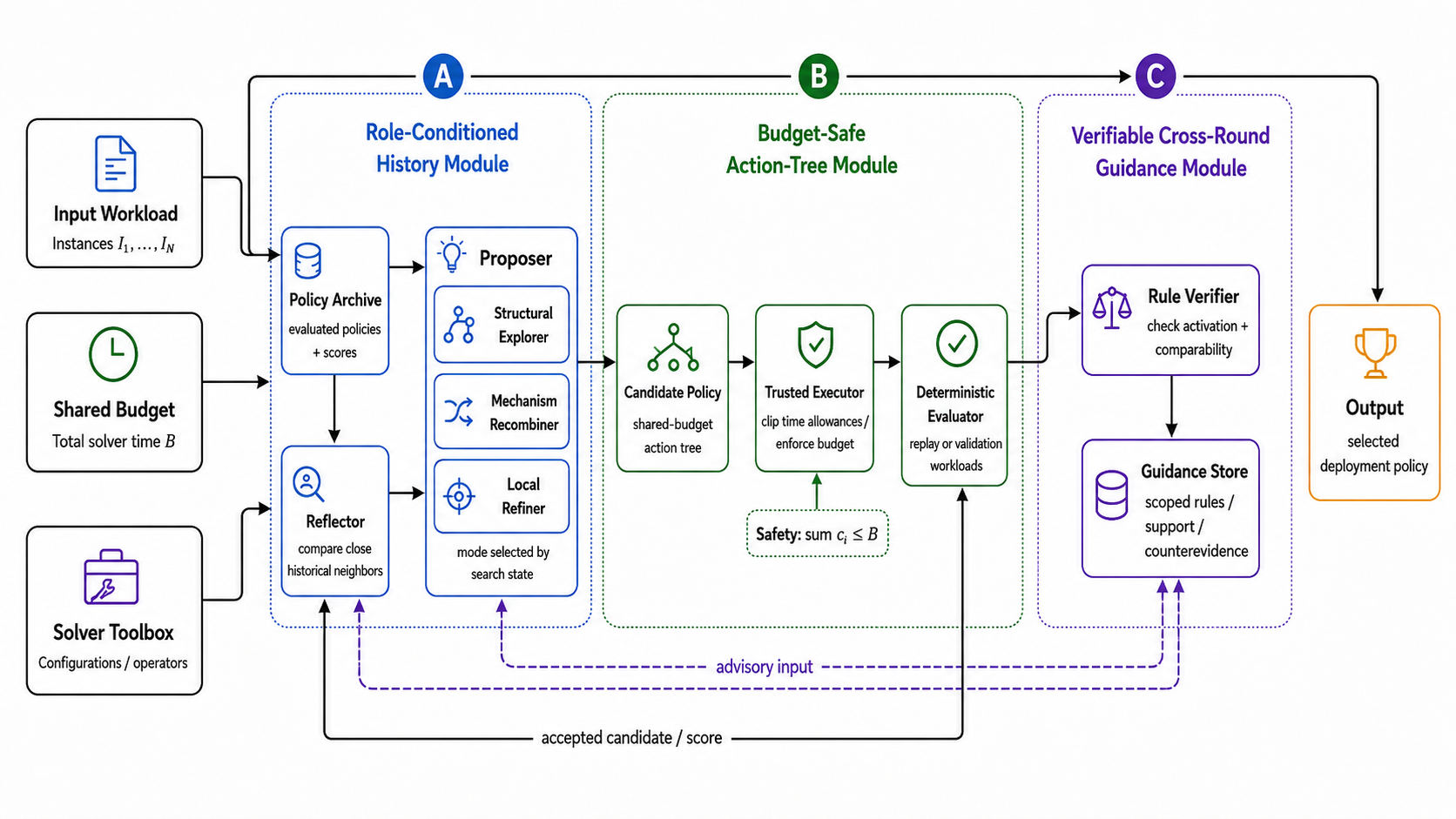}
     \vspace{-20pt}
    \caption{Overview of OPTAgent.}
    \label{fig:optagent}
    \vspace{-10pt}
\end{figure}
\vspace{-15pt}
\section{OPTAgent: Offline Policy Evolution and
Deployment-Time Execution}
\label{sec:method}
OPTAgent separates offline policy evolution from deployment-time policy execution. Offline, an LLM-guided propose--evaluate--select loop evolves an initial Action-Tree policy for the target deployment specification. The selected policy is then frozen and executed deterministically at runtime. LLM inference, reflection, and policy modification therefore occur only offline. Deployment consists only of policy traversal and numerical solver execution (orange box of Figure~\ref{fig:optagent}).

\subsection{Policy Space and Deployment Objective}
\label{sec:policy-objective}
A deployment specification is defined by \(\mathcal S_N=(\mathcal D_N,\mathcal J,B)\), where \(\mathcal D_N\) is a distribution of potential workloads consisting of \(N\) optimization instances, \(\mathcal J\) is the workload-level objective, and \(B\) is the shared computational budget. A realized workload from the distribution is denoted by \(W_N=(I_1,\ldots,I_N)\sim\mathcal D_N\).
Let \(\mathcal M\) denote the set of solver methods and let \(\Pi(\mathcal M)\) denote the space of deployable Action-Tree policies constructed from these methods.
For a policy \(P\in\Pi(\mathcal M)\) and workload \(W_N\), let
\(H_n(P,W_N)\) be the number of solver calls executed on instance
\(I_n\). The \(h\)-th such call executes a method
\(m_{n,h}(P,W_N)\in\mathcal M\) and consumes
\(c_{n,h}(P,W_N)\) units of solver time. Let
{\setlength{\abovedisplayskip}{1pt}
\setlength{\belowdisplayskip}{2pt}\[
F(P;W_N)
=
\sum_{n=1}^{N}
\mathbf 1\{I_n\text{ is solved feasibly under }P\}
\]}
define the number of feasibly solved instances, and let
{\setlength{\abovedisplayskip}{1pt}
\setlength{\belowdisplayskip}{3pt}\[
Q(P;W_N)
=
\sum_{n:\,I_n\text{ solved feasibly under }P}
f_n(P;W_N)
\]}
define the sum of their final instance-level objective values. OPTAgent
then targets
{\setlength{\abovedisplayskip}{1pt}
\setlength{\belowdisplayskip}{2pt}\[
\begin{aligned}
P^\star
\in
\operatorname*{lex\,argmax}_{P\in\Pi(\mathcal M)}
&\quad
\underbrace{
\left(
\mathbb E_{W_N\sim\mathcal D_N}[F(P;W_N)],
-
\mathbb E_{W_N\sim\mathcal D_N}[Q(P;W_N)]
\right)
}_{\mathcal J(P;\mathcal D_N)}
\\
\text{\rm s.t.}
&\quad
\sum_{n=1}^{N}
\sum_{h=1}^{H_n(P,W_N)}
c_{n,h}(P,W_N)
\le B,
\qquad
\forall W_N\in\operatorname{supp}(\mathcal D_N).
\end{aligned}
\tag{1}
\]}
The lexicographic objective first maximizes the expected number of
feasibly solved instances and then minimizes their aggregate objective value. In the current single-slot setting, solver calls are executed sequentially, so the double sum is the total solver time consumed across the workload. In offline policy evolution, the expectations in~(1) are estimated by empirical averages over the adaptive-validation workloads.  The details of the policy space are provided in Appendix \ref{app:policy-space}.

\subsection{Offline Policy Evolution}
\label{sec:offline-evolution}

Figure~\ref{fig:optagent} organizes each evolution round into three modules. Panel~A selects a proposer role and retrieves role-specific context from the Policy Archive. Panel~B evaluates the resulting Action-Tree on the designated validation workloads. The score and accepted candidate return to the archive, and the incumbent \(P^{(t)}\) is replaced only under strict lexicographic improvement. Algorithm~\ref{alg:optagent-evolution} gives the pseudocode.

\paragraph{Role-Conditioned History Module.}
In panel~A, the archive stores evaluated policies and scores for the Proposer and Reflector. The \emph{Structural Explorer} uses strong, behaviorally diverse policies to modify topology or routing; the \emph{Mechanism Recombiner} combines complementary mechanisms from different policies; and the \emph{Local Refiner} uses the selected parent, reflection, and related policies to make a bounded edit. The Reflector compares policy pairs with meaningful performance gaps to identify changes that may explain their outcomes.

\paragraph{Verifiable Cross-Round Guidance Module.}
In panel~C, the Rule Verifier checks whether a proposed intervention was activated and evaluated comparably, then labels its evidence as supporting, non-supporting, or inconclusive. The Guidance Store retains verified rules and counterevidence, which return as advisory input to later proposals and reflections without bypassing the trusted evaluation in panel~B. After evolution, the selected policy is emitted for deterministic deployment.

\subsection{Deployment-Time Execution and Computation Budget Enforcement}
\label{sec:deployment-execution}

At deployment, policy evolution stops and the deterministic runtime applies the frozen policy \(P^\star\) to a new workload. Iteratively, the policy either selects an unresolved instance  or continues the current one, invokes a solver method, and transitions according to the observed outcome. The runtime clips every requested time allowance against the remaining shared computation budget, thereby enforcing the constraint in~(1).

Deployment uses no LLM calls, candidate generation, archive retrieval, reflection, adaptive-validation data, or online policy modification.

\subsection{Role of LLM}
\paragraph{Efficient search over a large policy space.}
Even a simple six-node topology with 19 solver methods and ten allowance choices per node yields \(5\times10^{13}\) configurations, before considering transitions, interrupts, and conditions. Rather than enumerating this space, the LLM uses evaluation history, verifiable rules, and distilled guidance to propose efficient policy search.

\paragraph{Expansion of the policy space.}
The LLM can compose new conditions and derived metrics from registered solver-state features, allowing evolution to consider policies beyond a fixed set of predefined thresholds. 

\paragraph{Transferable search knowledge.}
The LLM can distill evaluation experience into falsifiable rules about which policy changes may help and under what conditions. These rules can guide later rounds and seed policy evolution for related deployment cases, rather than restarting search from scratch.

\section{Experiments}
\label{sec:experiment}

\paragraph{Experimental Setting.}
We evaluate whether OPTAgent discovers better shared-computational-budget policies than standard fixed, adaptive, and agent-based baselines. In each vehicle-routing problem with time windows (VRPTW) instance, a capacitated fleet serves customers while minimizing travel cost and penalties for lateness and route overtime. Each workload contains \(N=3\) instances sharing a total computational budget \(B\in\{60,200\}\) seconds. Dataset details appear in Appendix~\ref{app:dataset}.

We compare Equal Split, Adaptive Stop, Direct LLM Agent, and OPTAgent. Both agents use 50 proposal rounds, with potentially different offline evaluation counts (Appendix~\ref{app:baseline}). Policy discovery deterministically replays recorded solver traces, while only selected policies are executed on held-out workloads. Evaluation is lexicographic: first maximize the mean feasible count \(\bar F\), then minimize objective value at equal positive feasibility. We also report the full-workload solve rate \(R_{\mathrm{full}}\) and \(Q_{\mathrm{common}}\), the mean objective over ordered episodes on which all methods solve the same positive number of instances.

\begin{table}[t]
\label{tab:heldout}
\centering
\small
\setlength{\tabcolsep}{4pt}
\caption{Held-out performance under shared computational budgets of \(60\) and \(200\) seconds.}
\label{tab:main_results}
\begin{tabular}{lccc@{\hspace{8pt}}ccc}
\toprule
& \multicolumn{3}{c}{\textbf{60-second budget}}
& \multicolumn{3}{c}{\textbf{200-second budget}} \\
\cmidrule(lr){2-4}
\cmidrule(lr){5-7}
Method
& \(\bar F\)
& \(R_{\mathrm{full}}\)
& \(Q_{\mathrm{common}}(\times 10^6)\)
& \(\bar F\)
& \(R_{\mathrm{full}}\)
& \(Q_{\mathrm{common}}(\times 10^6)\) \\
\midrule
Equal Split
& 1.350 & 0.167 & 1.079
& 2.000 & 0.283 & 1.231 \\

Adaptive Stop
& 1.367 & 0.183 & 1.084
& 2.000 & 0.283 & 1.307 \\

Direct LLM Agent
& 1.620 & 0.200 & 1.240
& 2.000 & 0.283 & 1.012 \\

OPTAgent
& \textbf{1.800} & 0.223 & 1.308
& 2.000 & 0.283 & \textbf{0.958} \\
\bottomrule
\end{tabular}
\vspace{-10pt}
\end{table}

At the 60-second budget, OPTAgent attains the highest feasible coverage but also the largest reported objective, $Q_{\mathrm{common}}$. This result is consistent with the feasibility-first lexicographic objective: under a tight budget, allocating more computation to obtain feasible incumbents for difficult instances can leave less time to polish objective quality on instances that all methods already solve. At 200 seconds, all methods reach the same feasibility, while OPTAgent attains the lowest $Q_{\mathrm{common}}$, indicating that once feasible coverage saturates, its learned policy can use the additional budget to improve solution quality. Thus, the results demonstrate a deployment-dependent feasibility--quality trade-off rather than simultaneous dominance on both criteria.

\section{Discussion}
OPTAgent improves feasibility or solution quality in the tested settings while producing a deterministic, auditable controller with no LLM in the deployment path. The current study provides a proof of concept on small soft-VRPTW workloads with a single sequential compute resource. Broader generalization and comparisons with established algorithm-selection, scheduling, and LLM program-search methods remain to be evaluated. Future work will extend OPTAgent to multi-compute settings, where policies must jointly allocate solver methods, instances, and heterogeneous parallel resources.

\bibliographystyle{plainnat}
\bibliography{references}

\appendix
\section{Related Work}\label{Sec:related_works}
\paragraph{LLM-guided synthesis for optimization.} LLM-based systems increasingly automate different layers of the optimization stack \citep{Xiu2026LLM4ORSurvey}. General program-search frameworks generate executable variants and iteratively improve them through evaluator feedback \citep{RomeraParedes2024FunSearch,Liu2024EoH,Ye2024ReEvo, Liu2024LLM4AD,Novikov2025AlphaEvolve,Chen2026A2DEPT}. Within optimization, OptiMUS~\citep{AhmadiTeshnizi2024OptiMUS} and OR-LLM-Agent~\citep{ORLLMAgent2025} construct models and solver code \citep{ChainOfExperts2024,Thind2025OptimAI,ORR12025,AutoOR2026, ORPilot2026,Lin2026AgoraOpt}; MLEvolve~\citep{Du2026MLEvolve} searches over long-horizon algorithm designs; and ReOpt-LLM~\citep{Ye2026ReOptLLM} selects model patches and solver-aware re-optimization techniques. LLM4Branch \citep{Hou2026LLM4Branch} and AILS-AHD~\citep{Xie2026AILSAHD} further discover executable branching and ruin policies within fixed solver pipelines. These works automate the construction or improvement of individual optimization artifacts \citep{SolverLLM2025,Wang2026FormalizeDontOptimize, Voboril2026ConstraintModels}. \textsc{OPTAgent} instead targets their deployment-level composition: given a heterogeneous toolbox, workload distribution, objective, and computational budget, it synthesizes the outer policy that coordinates tool use across the workload. \paragraph{LLMs as online OR decision makers.} A complementary line places LLM inference directly in the operational loop \citep{Quan2024InvAgent,Zhang2025GridAgent,Baek2026InventoryAgents}. LLMLight~\citep{Lai2025LLMLight,Zou2026TrafficR1,Lai2026TrafficClaw} selects traffic-signal actions, LLM-ODDR~\citep{Lyu2025LLMODDR} supports dispatch and repositioning, ReflecSched~\citep{Cao2025ReflecSched,Cao2026RACESched} selects dynamic scheduling actions, and LLM-guided objective evolution \citep{Zhang2025MoD} repeatedly adapts the objective of an online mobility optimizer. In these systems, the LLM directly shapes the current action, objective, or solve strategy at deployment time rather than first materializing that behavior as a persistent controller. DynaSchedBench \citep{Cao2026DynaSchedBench} further finds that richer observations, tool calls, and refinement do not reliably improve step-wise LLM scheduling, with leading models remaining comparable to strong dispatching heuristics. \textsc{OPTAgent} therefore confines LLM inference to offline policy synthesis and deploys a compiled deterministic controller, a distinction that is especially important under a shared, nonrenewable computational budget, where each allocation affects all subsequent decisions \citep{Long2026SupplyChainAgents}.
\section{Benchmark-Derived Soft-VRPTW Dataset}
\label{app:dataset}
We evaluate OPTAgent on 60 benchmark-derived vehicle-routing instances: 30 are derived from the Homberger VRPTW benchmark \citep{homberger1999two}, and 30 are derived from CVRPLIB Set X \citep{uchoa2017new}. Each source contributes ten instances with 60, 100, and 140 customers. We partition the resulting instances by base-instance lineage into 36 discovery, 12 adaptive-validation, and 12 locked-test instances; no base lineage appears in more than one split. Policies are developed using only the discovery and adaptive-validation splits, while the locked test is evaluated only after policy selection.

\section{Implemented Solver Portfolio}
\label{app:methods}
All policy actions invoke Gurobi, but they may select different registered solver methods. We use \emph{method} rather than \emph{formulation} as the umbrella term: some methods change the mathematical model, whereas others change the search strategy, restrict the arc set, construct a warm start, add valid inequalities, or decompose the model. The common soft-window objective is
\[
    \min\;
    \sum_{k}\sum_{(i,j)} c_{ij}x_{ijk}
    + \rho_{L}\sum_i \ell_i
    + \rho_{O}\sum_k o_k,
\]
where the three terms represent travel cost, customer lateness, and route overtime, respectively. Tables~\ref{tab:methods-1}--\ref{tab:methods-2} summarize all 19 methods used in OPTAgent.
\begin{table*}[t]
    \centering
    \footnotesize
    \setlength{\tabcolsep}{4pt}
    \caption{Baseline, search-control, and warm-start methods.}
    \label{tab:methods-1}
    \begin{tabularx}{\textwidth}{>{\raggedright\arraybackslash}p{0.20\textwidth} >{\raggedright\arraybackslash}p{0.18\textwidth} X}
        \toprule
        Method & Category & Implemented operation \\
        \midrule
        \texttt{dense\_default} & Baseline & Dense arc graph with the default Gurobi search configuration. \\
        \texttt{dense\_feasibility} & Search preset & Dense model with feasibility-oriented search (\texttt{MIPFocus=1}). \\
        \texttt{sparse\_fast} & Sparse preset & Restricts customer-to-customer arcs to a nearest-neighbor graph for faster model construction and search. \\
        \texttt{relaxation\_repair} & Sparse rescue & Uses a larger repair neighborhood together with feasibility-oriented search. \\
        \texttt{hard\_tw\_sparse} & Restricted formulation & Sets allowable lateness to zero and removes time-window-incompatible arcs. \\
        \texttt{norel\_probe} & Search preset & Allocates 40\% of the action allowance to Gurobi's NoRel phase and increases heuristic effort to seek an early incumbent. \\
        \texttt{bound\_prover} & Search preset & Uses bound-oriented search (\texttt{MIPFocus=3}) and aggressive built-in cuts. \\
        \texttt{polish\_rins} & Incumbent polish & Uses solution-improvement search, frequent RINS, increased heuristic effort, and a tighter MIP-gap target. \\
        \texttt{warmstart\_solomon} & Construction start & Builds a Solomon-I1-style insertion solution \citep{solomon1987algorithms} and passes its selected arcs to Gurobi as a MIP start. \\
        \texttt{warmstart\_split} & Construction start & Builds a nearest-neighbor giant tour and applies an exact Split dynamic program for that fixed order \citep{prins2004simple}. \\
        \texttt{warmstart\_sisr} & Metaheuristic start & Applies adjacent-string ruin and BLINKS-style recreation with the true soft-window objective \citep{christiaens2020slack}. \\
        \texttt{proximity\_polish} & Restricted polish & Starts from the SISR incumbent and searches for a solution improving its true cost by at least 2\%, with RINS enabled. \\
        \bottomrule
    \end{tabularx}
\end{table*}
\begin{table*}[t]
    \centering
    \footnotesize
    \setlength{\tabcolsep}{4pt}
    \caption{Structural reformulations, cutting-plane methods, and decompositions.}
    \label{tab:methods-2}
    \begin{tabularx}{\textwidth}{>{\raggedright\arraybackslash}p{0.20\textwidth} >{\raggedright\arraybackslash}p{0.18\textwidth} X}
        \toprule
        Method & Category & Implemented operation \\
        \midrule
        \texttt{flow\_capacity\_dense} & Reformulation & Replaces vehicle-indexed big-$M$ load propagation with a single-commodity load-flow formulation. \\
        \texttt{rcc\_flow\_dense} & User cuts & Combines the load-flow formulation with rounded-capacity cuts separated from fractional solutions. \\
        \texttt{rcc\_cvrpsep\_full} & User cuts & Uses a CVRPSEP-style cascade based on connected components, support-graph contraction, greedy growth, and local refinement \citep{lysgaard2004new}. \\
        \texttt{rcc\_exactflow} & User cuts & Augments the RCC cascade with root-oriented max-flow separation of a fractional capacity inequality. \\
        \texttt{benders\_time\_cuts} & Logic-based Benders & Uses a routing-and-capacity master without big-$M$ time variables; lazy subtour and ASAP schedule cuts enforce timing and price overtime. \\
        \texttt{benders\_fat} & Integer-cut Benders & Uses a vehicle-free two-index routing master with load flow and disaggregated lateness/overtime variables; lazy integer-solution cuts price the realized schedule. \\
        \texttt{benders\_slim} & Integer-cut Benders & Uses the same routing master but replaces disaggregated penalty variables by one aggregate schedule-penalty variable and aggregate integer cuts. \\
        \bottomrule
    \end{tabularx}
\end{table*}

\section{Baseline Methods}
\label{app:baseline}
\emph{Equal Split} assigns \(B/N\) seconds to each instance using a fixed solver configuration. \emph{Adaptive Stop} interrupts an instance after a fixed stagnation criterion and reallocates its unused time to the remaining unresolved instances. The configuration is selected by the best fixed method on development data. \emph{Direct LLM Agent} iteratively proposes one complete policy per round from the current incumbent and its latest evaluation, but uses no historical-policy archive, reflector, or reusable cross-round guidance. \emph{OPTAgent} uses the same per-workload solver budget \(B\) while combining structural exploration, mechanism recombination, and local refinement with role-conditioned history and verifiable cross-round guidance. The same LLM, decoding parameters, and candidate-evaluation protocol are used for both agent-based methods. OPTAgent's optional local tuner can perform additional trace-based policy evaluations within a round, so equal proposal counts do not guarantee equal offline evaluation counts or computational cost.

\section{Action-Tree Policy Space}
\label{app:policy-space}
\begin{figure}
    \centering
    \includegraphics[width=0.90\linewidth]{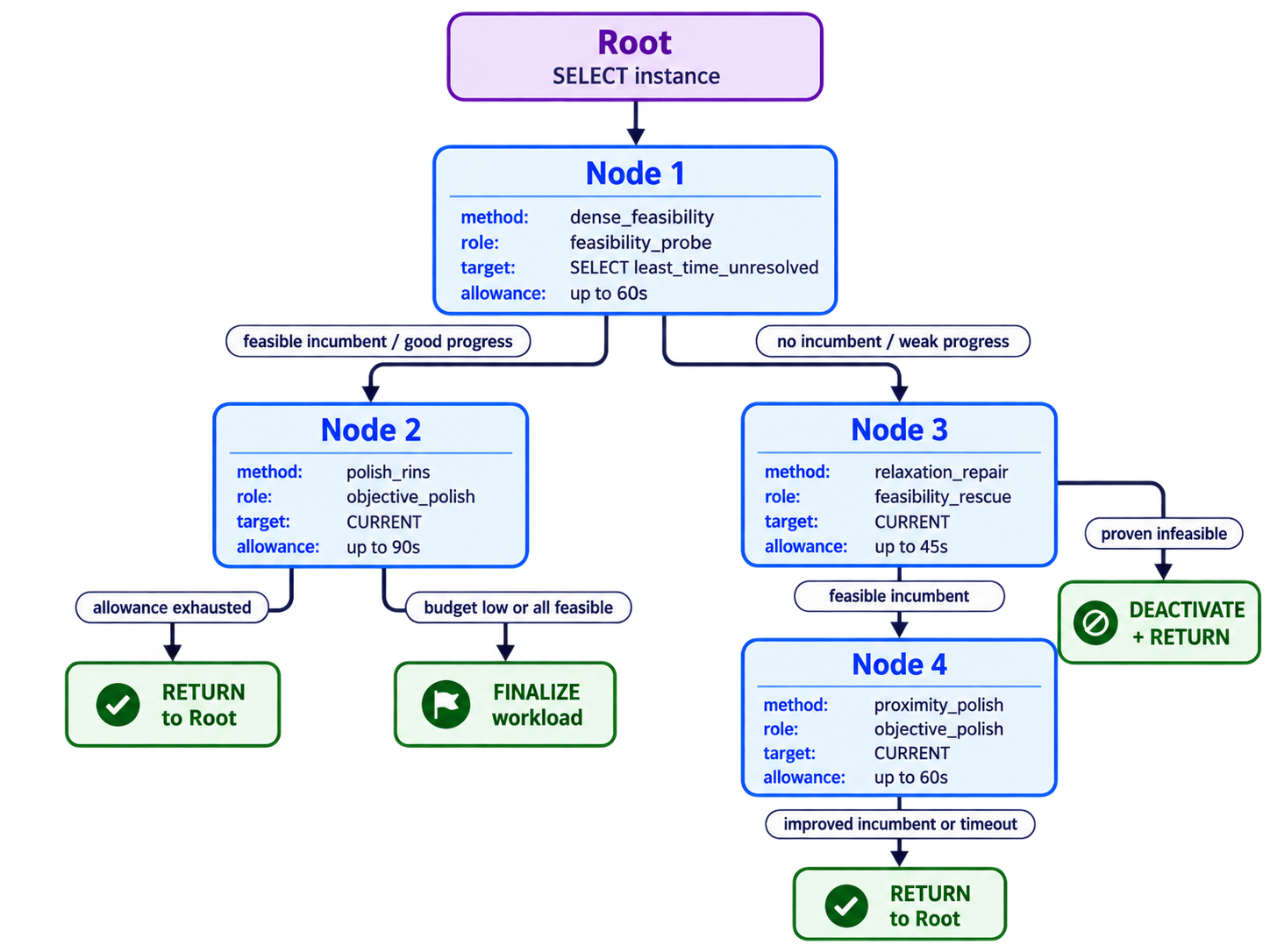}
    \caption{Example of an Action-Tree policy for a single compute resource. Each node applies a registered solver method to the selected or current instance, and each edge represents an event- or outcome-dependent transition. Each node has 4 independent parameters that the policy optimization selects (method, role, target, and allowance).}
    \label{fig:policy}
\end{figure}
\paragraph{Solver-method registry.}
Let
\[
\mathcal M=\{\mathsf{Method}_1,\ldots,\mathsf{Method}_{19}\}
\]
denote the registered solver-method portfolio described in Appendix~\ref{app:methods}. All methods invoke Gurobi, but they expose different optimization capabilities, including alternative formulations, search configurations, sparse arc sets, construction
heuristics, warm starts, cutting-plane procedures, and decompositions. A policy selects among these registered methods with default Gurobi parameters.

\paragraph{Policy graph.}
A policy \(P\in\Pi(\mathcal M)\) is a rooted action-stage directed acyclic graph. Every node must be reachable from the root, and the root must select a workload instance before any node may continue a current instance. Although \textsc{Goto} edges form an acyclic graph, a \textsc{Return} transition may restart traversal at the root. The policy can therefore revisit an instance in a later traversal without introducing a cycle into the node graph. Policy-level limits on the numbers of traversals and solver actions provide termination guards independently of the remaining computational budget.
Each node \(v\) specifies
\[
a_v
=
\bigl(
m_v,\rho_v,q_v,\tau_v,\Gamma_v,\delta_v
\bigr),
\]
where \(m_v\in\mathcal M\) is the registered solver method, \(\rho_v\) is its semantic role, \(q_v\) is its instance-targeting rule, \(\tau_v\) is its time-allowance expression,
\(\Gamma_v\) is a collection of interruption rules, and \(\delta_v\) maps events and outcomes to transitions. The method \(m_v\) determines its registry-owned solver configuration. Thus, two nodes that select the same method share that method's registered configuration, although they may still differ in role, targeting, allowance, interruptions, and routing.
All node definitions are fixed after policy selection and are not indexed by workload instance. Their realized behavior nevertheless depends on the current instance and workload state through the targeting, allowance, and interruption expressions. Parameters are not inherited from the preceding node or propagated along an edge.

\paragraph{Node roles and instance targeting.}
A node has one of three semantic roles: \texttt{feasibility\_probe}, \texttt{feasibility\_rescue}, or \texttt{objective\_polish}. These roles express the intended function of a node while the selected method \(m_v\) determines the numerical
procedure that it executes. A node uses one of two targeting modes. A \textsc{Select} node chooses an eligible workload instance, whereas a \textsc{Current} node continues the instance selected earlier in the current traversal. A \textsc{Select} node may use one of three trusted selectors:
\begin{itemize}[leftmargin=*]
    \item \texttt{least\_cumulative\_solver\_time\_unresolved} selects an active instance without a feasible incumbent, prioritizing the one that has received the least solver time; 
    \item \texttt{least\_cumulative\_solver\_time\_feasible} selects an active instance with a feasible incumbent under the same least-served rule.
    \item \texttt{least\_cumulative\_solver\_time\_active} selects any active instance, regardless of its feasibility status, prioritizing the one that has received the least solver time;
\end{itemize}

\paragraph{Interruptions and transitions.}
Each node may define interruption rules that are evaluated while its solver method is running. A rule specifies a Boolean condition, priority, persistence requirement, and transition effect. Conditions may respond to solver events, including first incumbent, incumbent improvement, bound improvement, and heartbeat observations, or to expressions over the current workload and solver state. After an interruption, solver event, or normalized action outcome, the policy applies one of four effects:
\[
\{
\textsc{Goto},
\textsc{Return},
\textsc{Deactivate-and-Return},
\textsc{Finalize}
\}.
\]
Their semantics are:
\begin{itemize}[leftmargin=*]
    \item \textsc{Goto} transfers control to another node while
    retaining the currently selected instance;
    \item \textsc{Return} ends the current traversal and restarts at
    the root, where another eligible instance may be selected;
    \item \textsc{Deactivate-and-Return} removes the current instance
    from subsequent selection and then restarts at the root; and
    \item \textsc{Finalize} terminates execution of the workload.
\end{itemize}
Normalized outcomes include allowance exhaustion, insufficient safe budget, absence of an eligible instance, optimality, proven infeasibility, solver error, and a default outcome.

\paragraph{Structure-frozen local tuner.}
When the Local Refiner requests numerical tuning, it selects one registered policy coordinate and provides lower and upper bounds containing its current value. Trusted code validates this range against the coordinate's hard bounds, constructs a deterministic grid, and replays the raw and modified policies on the frozen tuning workloads. The winner is selected using the same feasibility-first lexicographic comparator as policy evolution before entering the unchanged outer validation and promotion procedure. This tuner changes no policy structure or method choice and requires no additional LLM calls.

\begin{algorithm}[t]
\caption{Role-Conditioned OPTAgent Policy Evolution}
\label{alg:optagent-evolution}
\begin{algorithmic}[1]
\Require Workload \(W_N\), shared budget \(B\), solver toolbox
\(\mathcal M\), initial policy \(P\), and number of rounds \(T\)

\State Evaluate \(P\) and initialize the policy archive

\For{each evolution round}
    \State Select a proposer role from
    \{\textsc{Structural Explorer}, \textsc{Mechanism Recombiner},
    \textsc{Local Refiner}\}

    \State Retrieve role-relevant evaluated policies from the archive

    \State \(\widetilde P \gets
    \textsc{LLM-Proposer}
    (W_N,B,\mathcal M,P,\text{retrieved policies},\text{role})\)

    \State \(\textit{result} \gets
    \textsc{Evaluate}(\widetilde P)\)

    \State \(\textit{accepted} \gets
    \textsc{Promotion}(P,\widetilde P,\textit{result})\)

    \State \(\textit{reflection} \gets
    \textsc{LLM-Reflect}
    (P,\widetilde P,\textit{result},\textit{accepted})\)

    \State \(\textsc{Check-and-Store-Rules}
    (\textit{reflection},\textit{result})\)

    \State Add the candidate, result, and reflection to the archive

    \If{\(\textit{accepted}\)}
        \State \(P \gets \widetilde P\)
    \EndIf
\EndFor

\State \Return \(P\) for deterministic deployment-time execution
\end{algorithmic}
\end{algorithm}

\section{Additional Experiment Details and Results}
\paragraph{LLM and role prompts.}
We use GPT-5.4 through the Codex CLI with high reasoning effort for 50 proposal rounds. Every prompt requests one complete JSON Action-Tree but changes the search role: the \emph{Structural Explorer} is asked to alter topology or routing using structurally diverse examples; the \emph{Local Refiner} improves a selected parent and may request bounded tuning of one numerical coordinate; and the \emph{Mechanism Recombiner} receives moderate-similarity, high-performing references and may transfer a useful mechanism into a complete candidate. Trusted code, rather than the LLM, validates the schema, budget safety, and executable policy. Exact rendered prompts and raw outputs are retained in the run artifacts.
 
\paragraph{Solver configuration.}
Reference solver traces were generated with Gurobi 12.0.3 using four CPU threads per solve; each registered method otherwise uses its default configuration.

\begin{figure}[!htbp]
    \centering
    \includegraphics[width=0.95\linewidth]{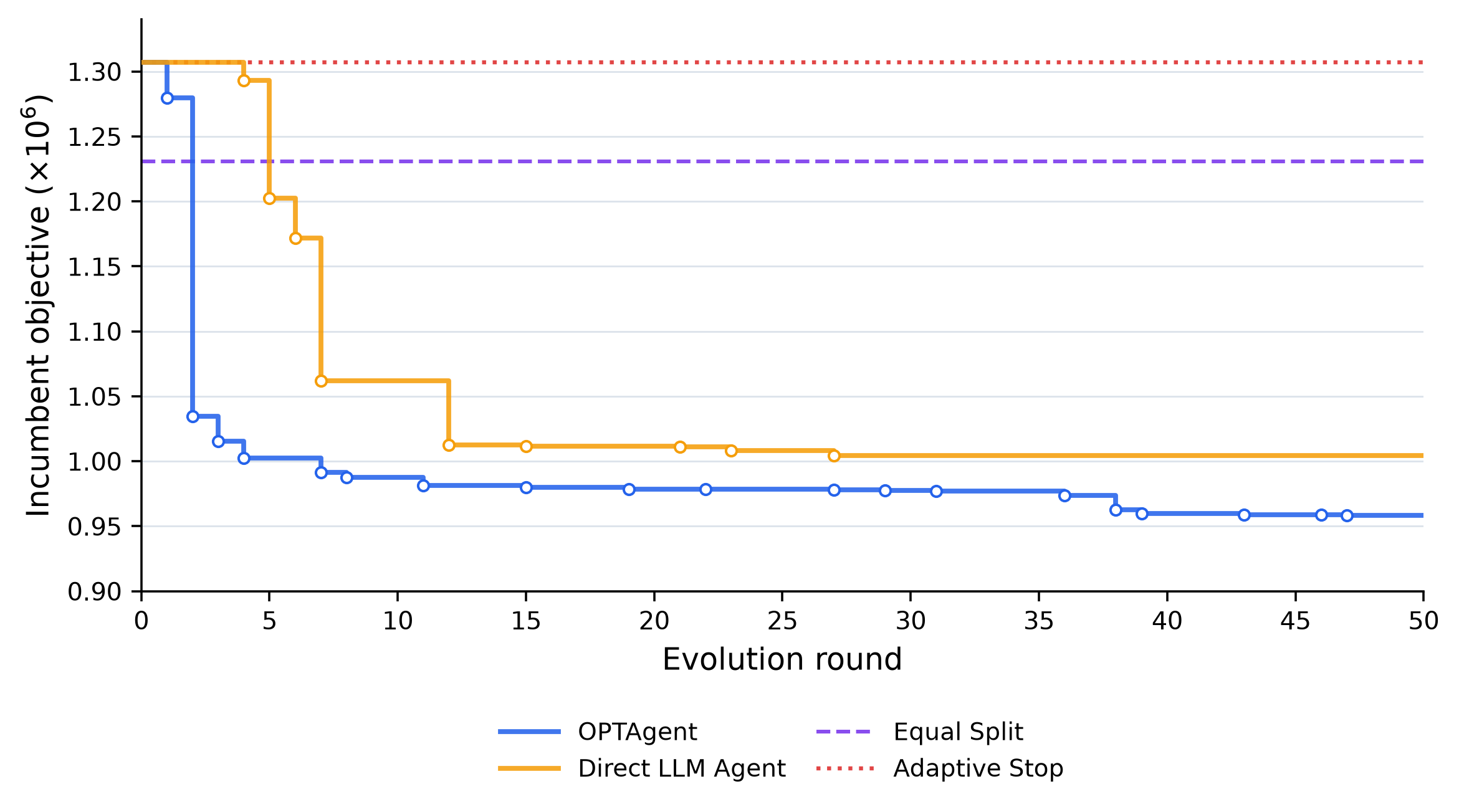}
    \caption{Evolution of objective sum over rounds in the \(200\) seconds run.}
    \label{fig:evolve}
\end{figure}

\end{document}